\documentclass[preprint,12pt,authoryear]{elsarticle}

\usepackage{amssymb}
\usepackage{amsmath}
\usepackage{amsfonts}

\usepackage{algorithmic}
\usepackage{algorithm}
\usepackage{array}
\usepackage[caption=false,font=normalsize,labelfont=sf,textfont=sf]{subfig}
\usepackage{textcomp}
\usepackage{stfloats}
\usepackage{url}
\usepackage[font=bf, labelfont=bf]{caption}
\usepackage{siunitx}
\usepackage{verbatim}
\usepackage{graphicx}
\usepackage{rotating}
\usepackage{booktabs}
\usepackage{makecell}

\makeatletter
\let\ps@pprintTitle\ps@plain
\makeatother
\begin{document}

\begin{frontmatter}

\title{Lightweight Deep Learning for Wind Power Forecasting: An Efficient Decoupled Spatio-Temporal Adaptive Network}

\author[1]{Junyu Ke}
\author[2]{Zhichen Lai\corref{cor1}}
\author[1]{Xu Cheng\corref{cor1}}
\cortext[cor1]{Zhichen Lai and Xu Cheng are co-corresponding authors.}

\affiliation[1]{organization={Tianjin University of Technology},country={China}}
\affiliation[2]{organization={Fuzhou University},country={China}}

\begin{abstract}
Accurate wind power forecasting is essential for improving the efficiency, reliability, and stability of modern power grids, enabling better scheduling, load balancing, and renewable energy integration. However, existing deep learning models face critical challenges in practical deployment: (1) underutilization of spatial dependencies among turbines, (2) difficulty in modeling non-stationary temporal dynamics, and (3) high computational cost, which limits use in remote or resource-constrained wind farms.

To address these issues, we propose DSTA-Net, a lightweight and efficient deep learning framework tailored for wind power forecasting. DSTA-Net introduces a Decoupled Intrinsic-Dynamic Representation Learning (DIDRL) mechanism to separately model intrinsic spatial-temporal patterns and dynamic fluctuations. Additionally, we incorporate a lightweight WindCode module that compresses representations and enables fast inference, significantly reducing computational overhead.

Extensive experiments on real-world wind farm data demonstrate that DSTA-Net achieves state-of-the-art forecasting accuracy while using only 4\% of the FLOPs and 35\% of the latency compared to existing leading models. These results highlight its strong potential for real-time, on-site deployment in engineering applications.
\end{abstract}

\begin{keyword}
Wind Power Forecasting \sep Spatio-Temporal Deep Learning \sep Efficient Neural Networks \sep Edge Intelligence
\end{keyword}

\end{frontmatter}


\section{Introduction}
Wind energy has emerged as a cornerstone of the global transition to clean, sustainable, and renewable power systems~\citep{chen2021wind}. As nations strive for carbon neutrality and seek to reduce their dependence on fossil fuels, wind power offers a scalable, eco-friendly, and sustainable alternative~\citep{leung2012wind}. However, integrating wind energy into modern power grids poses significant challenges due to its inherent intermittency and unpredictability. If not effectively managed, these fluctuations can lead to grid instability, higher operational costs, and disruption in efficient energy scheduling~\citep{ayodele2012challenges, ahmed2020grid}.

Accurate wind power forecasting is crucial not only for maintaining the real-time balance between supply and demand but also for optimizing unit commitment, economic dispatch, and reserve allocation. Furthermore, reliable forecasts aid in preventive maintenance, reduce curtailment, and facilitate the intelligent operation of wind farms~\citep{lai2022multiscale}. As the penetration of wind energy increases, high-precision and low-latency forecasting solutions have become essential for enhancing the resilience and economic efficiency of power systems.

Recent advances in wind power forecasting have been largely driven by deep learning (DL) techniques~\citep{yang2021deep, liu2024development}, which excel at modeling complex and nonlinear relationships in time series data. State-of-the-art (SOTA) models typically utilize architectures such as recurrent neural networks (RNNs)\citep{qiu2024novel}, long short-term memory networks (LSTMs)\citep{kong2017short, sowmya2021stacked}, graph neural networks (GNNs), and Transformers to capture both temporal dependencies and spatial correlations across turbines. These models are often trained on large-scale historical datasets and leverage deep, multi-layer structures to enhance their expressive capabilities.

Despite their impressive performance, existing DL methods face several limitations that hinder their practical deployment and generalization. Through a systematic analysis, we identify the following three key challenges in current approaches:

\textbf{L1 (Insufficient Integration of Spatial Information).} Wind farms exhibit complex, multi-scale spatial dynamics influenced by factors such as terrain, wind shear, and wake effects. These lead to highly non-stationary spatial patterns that traditional models, which primarily focus on temporal sequences, often fail to capture. Moreover, correlations between turbines are dynamic and nonlinear, yet many existing models rely on intrinsic spatial graphs constructed from geographical proximity, making them less responsive to dynamic spatial variations~\citep{pinson2007trading}. Compounding this challenge is the uncertainty in spatial data quality—caused by sensor noise, missing values, and nonlinear wind flow—which further hampers the effective use of spatial features. However, current approaches predominantly focus on temporal pattern modeling, often treating spatial information as an auxiliary feature rather than fully exploiting its potential value~\citep{hanifi2020critical}.

\textbf{L2 (Challenges in Modeling Temporal Dynamics).} Wind speed and direction exhibit pronounced non-stationarity~\citep{wan2013probabilistic}, driven by complex and interacting factors such as large-scale weather systems, local terrain effects, and seasonal fluctuations. This results in highly dynamic and irregular temporal patterns in wind power generation. Additionally, turbine-level variability—stemming from operational status, mechanical degradation, and maintenance schedules—introduces further uncertainty. Many existing models, however, rely on fixed or rigid temporal structures, limiting their ability to adapt to sudden changes and stochastic variations in the data. This undermines both the accuracy of short-term predictions and the reliability of long-term forecasts. Thus, a key challenge lies in designing models that can flexibly capture evolving temporal dependencies while remaining robust to uncertainty~\citep{hanifi2020critical}.

\textbf{L3 (High Computational Cost Hindering Practical Deployment).} SOTA wind power forecasting models rely on DL modules such as GNNs, Transformer variants~\citep{Simeunovic_Schubnel_Alet_Carrillo_2022, 8371625}, and hybrid neural networks to model complex feature interactions with the input data. These models typically involve high-dimensional representation learning, attention-based computation, and iterative optimization, resulting in substantial computational overhead. Furthermore, wind power data is collected at high temporal resolutions, demanding models capable of real-time inference~\citep{buestan2024wind}. While many existing methods achieve high forecasting accuracy, their intensive resource requirements hinder deployment on turbine edge devices with limited computational capacity—especially in remote or offshore wind farms where local processing is essential.

To develop a wind power forecasting model that is not only accurate but also lightweight and deployment-friendly, we go beyond merely pursuing high forecasting accuracy. Instead, our goal is to strike a balance between accuracy and efficiency, enabling real-time and robust forecasting under practical constraints. To this end, we propose a novel feature extraction framework, Decoupled Intrinsic-Dynamic Representation Learning (DIDRL), which is specifically designed to address the three key limitations identified earlier.

At the core of DIDRL is a dual-stage architecture that disentangles intrinsic and dynamic components of wind power behavior. The first stage, the Intrinsic Pattern Memory (IPM) module, learns intrinsic spatial, temporal, and spatio-temporal features from historical data. Rather than relying on explicit spatial coordinates, it constructs adaptive embeddings that capture intrinsic properties of the wind farm—such as turbine layout and localized wind patterns—during training. These embeddings form a reusable feature bank that can be efficiently retrieved during inference, significantly reducing computational redundancy and enhancing the integration of spatial information.

Complementing this, the second stage, the Spectral Dynamic Extractor (SDE) module, targets the non-stationary and uncertain nature of wind power generation. It performs frequency-domain transformations along both temporal and spatial dimensions using Fourier-based operations, followed by lightweight MLPs, to isolate dynamic fluctuations from long-term trends. This allows the model to better capture short-term volatility and adapt to dynamic environmental changes.

By combining intrinsic and dynamic features into a unified representation, DIDRL not only improves forecasting accuracy but also reduces computational cost, making it well-suited for deployment on turbine edge devices in remote or resource-constrained wind farms. In this way, our method simultaneously addresses the spatial modeling gap, the challenge of temporal uncertainty, and the limitations of heavy computational overhead.

The key contributions are summarized as follows:
\begin{itemize}
    \item We propose a lightweight wind power forecasting model, \textbf{DSTA-Net}, which enhances existing methods by focusing on efficient and accurate extraction of spatiotemporal features.
    
    \item We design a novel dual-stage feature extraction framework, incorporating the \textbf{Intrinsic Pattern Memory (IPM)} module and the \textbf{Spectral Dynamic Extractor (SDE)} module. These modules respectively address the challenges of spatial feature integration and temporal dynamic modeling, while remaining highly efficient and suitable for real-time, resource-constrained ightweightment.
    
    \item Extensive experiments on real-world wind power forecasting datasets demonstrate that \textbf{DSTA-Net} achieves SOTA performance in both \textit{accuracy} and \textit{computational efficiency}, promoting the practical deployment of intelligent forecasting systems in large-scale wind farms.
\end{itemize}

The remainder of this paper is organized as follows: Section~\ref{sec:related_work} reviews the related work; Section~\ref{sec:methodology} presents the proposed methodology; Section~\ref{sec:experience} outlines the experimental setup and results. Finally, Section~\ref{sec:conclusions} concludes the paper and suggests directions for future research.

\section{Related Work}
\label{sec:related_work}
\subsection{Spatiotemporal Time Series Modeling}
Spatiotemporal time series modeling is extensively studied in sensor systems. Traditional statistical methods, such as ARIMA and Kalman filtering~\citep{box2015time}, provide reliable short-term forecasting performance. However, their reliance on linear assumptions significantly limits their effectiveness in capturing complex nonlinear patterns in spatiotemporal data.

In recent years, deep learning has achieved remarkable accuracy. Models such as long short-term memory (LSTM) and convolutional neural networks (CNNs) are widely adopted to enhance temporal dependency modeling and extract spatial features. For instance, Shi et al.~\citep{shi2020convolutional} leveraged a hybrid LSTM-CNN architecture to capture both spatial distribution patterns and temporal dynamics. Khodayar et al.~\citep{khodayar2018spatio} proposed a graph-based deep learning model to learn spatiotemporal features. Some hybrid models, such as the one proposed by Ko et al.~\citep{ko2020deep}, combine deep residual networks with Bidirectional LSTM to address overfitting issues often encountered in stacked Bi-LSTM architectures for time-series prediction.

More recently, Transformer-based models have demonstrated strong performance. Liang et al.~\citep{liang2024wpformer} proposed a Transformer-based model architecture that effectively captures the spatiotemporal characteristics of data. By incorporating an autocorrelation mechanism, their model enhances the understanding of temporal variation patterns, leading to improved forecasting performance. Despite these advancements, the high computational cost of such models remains a major bottleneck for deployment in resource-constrained environments. Therefore, there is a pressing need for models that strike a balance between low computational overhead and high forecasting accuracy.

\subsection{Spatiotemporal Modeling for Wind Power Forecasting}
Wind power forecasting (WPF) data inherently exhibits spatiotemporal dependencies, where power generation is influenced by both past temporal observations and spatial interactions among turbines. This makes WPF a quintessential example of spatiotemporal data, where modeling both time and space is essential to accurate forecasting. Current approaches for spatiotemporal sequence modeling typically rely on separate feature extraction along the temporal and spatial dimensions~\citep{zheng2020gman, grigsby2021long, woo2022etsformer}. In the temporal domain, existing studies have utilized models based on CNNs, LSTMs, and Transformers to capture both short-term and long-term dependencies~\citep{grigsby2021long, fu2022temporal}. In the spatial domain, Li et al. notably introduced Graph Neural Networks (GNNs) to learn spatial information by constructing undirected graphs of turbine relationships~\citep{li2022spatiotemporal}. Other methods incorporate geographical location data into adjacency matrices to embed spatial dependencies within the model~\citep{fang2021spatial, ke2017short}. However, these methods often treat temporal and spatial dependencies independently, overlooking the interactions between spatiotemporal features. This decoupled modeling strategy can lead to suboptimal learning and reduced forecasting accuracy, especially in complex and highly dynamic wind farm environments.

In this study, we address these challenges by integrating an adaptive spatiotemporal representation, allowing for adaptive learning of both spatial and temporal dependencies. Unlike conventional methods that treat spatial and temporal features separately, our framework enables a more holistic representation of wind farm dynamics, leading to improved generalization across diverse geographical and operational conditions.
\begin{sidewaysfigure}

    \centering
    \includegraphics[scale=0.69]{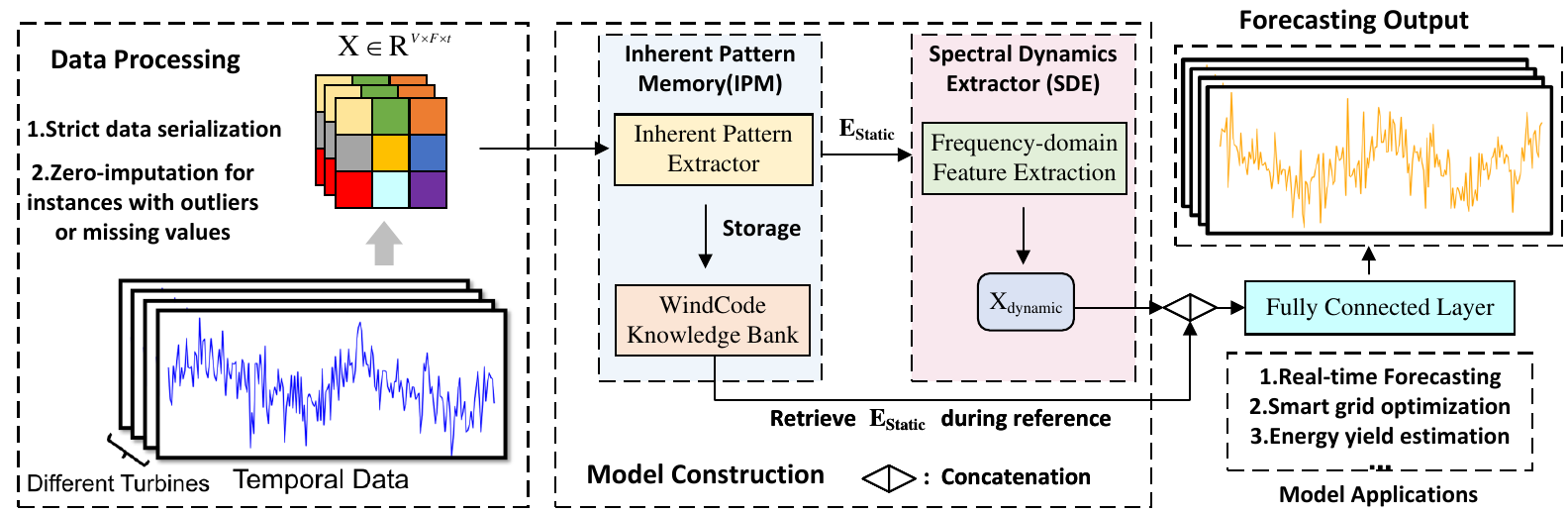}
    \caption{Overview of DSTA-Net.}
    \label{DSTA_Architecture}
\end{sidewaysfigure}

\section{Methodology}
\label{sec:methodology}  
In this section, we introduce our proposed methodology for wind power forecasting by developing a novel \emph{Decoupled Intrinsic-Dynamic Representation Learning (DIDRL)} framework. Our approach is designed to tackle the challenges of capturing both intrinsic and dynamic patterns in wind turbine data without relying on explicit geographical information.

\subsection{Problem Definition}  
Consider a wind farm consisting of $N$ turbines. We have access to a historical dataset $D$ containing time series data up to time $T$. At each time step $t$, we obtain a feature matrix $\mathcal{P}_t \in \mathbb{R}^{N \times F}$, where $F$ is the number of features for each turbine, and a corresponding power output vector $\mathbf{y}_t \in \mathbb{R}^N$ generated by the $N$ turbines. Formally, this problem can be defined as:
\begin{equation}
    \hat{\mathbf{Y}}_{t+1:t+h} = f \left( \mathcal{P}_{t-H+1:t} \right),
\end{equation}
where $\hat{\mathbf{Y}}_{t+1:t+h} \in \mathbb{R}^{N \times h}$ is the matrix of predicted wind power outputs for all $N$ turbines over the next $h$ time steps, and $\mathcal{P}_{t-H+1:t} \in \mathbb{R}^{H \times N \times F}$ represents the historical sequence of feature matrices over a look-back window of size $H$. The intrinsic spatiotemporal dynamic interactions within the wind farm, where the power output of one turbine is influenced by its own historical patterns as well as the conditions and interactions with neighboring turbines, necessitate a model that efficiently extracts spatiotemporal features.

\subsection{DSTA-Net Framework Overview}
The proposed \emph{DSTA-Net} model comprises two principal phases: data preprocessing and model construction (see Fig.~\ref{DSTA_Architecture}). During the data preprocessing phase, we implement rigorous data cleansing and sequence standardization protocols. Specifically, for each wind turbine, discontinuous temporal segments are systematically eliminated to ensure sequence integrity. Furthermore, instances containing non-physical measurements (e.g., negative power values or anomalous spikes) and missing power records are rectified through zero-imputation, thereby maintaining data consistency and preventing numerical instability during model training.

The model construction phase introduces two novel components: a \emph{Decoupled Intrinsic-Dynamic Representation Learning (DIDRL)} framework for dual-stage spatiotemporal feature extraction, and the WindCode mechanism as an efficient codebook implementation for real-time performance enhancement. The \emph{DIDRL} architecture integrates two specialized modules: an \emph{Intrinsic Pattern Memory (IPM)} unit for intrinsic feature preservation and a \emph{Spectral Dynamics Extractor (SDE)} for dynamic pattern capture. This lightweight neural framework is specifically designed to model complex wind farm spatiotemporal dependencies while maintaining computational efficiency for edge deployment in resource-constrained turbine environments.

\subsection{Decoupled Intrinsic-Dynamic Representation Learning (DIDRL) Framework}  
Compared to traditional end-to-end models, DSTA-Net adopts a novel feature decoupling architecture—the \emph{Decoupled Intrinsic-Dynamic Representation Learning (DIDRL)} Framework. We rethink the extraction of pattern features, categorizing the data patterns into intrinsic patterns (such as periodic and spatial features) and dynamic patterns (capturing fluctuations at specific timestamps and relationships between turbines and environmental factors). Unlike conventional approaches, DIDRL extracts these patterns simultaneously. Due to their intrinsic nature, features with long-term consistency reoccur over time, allowing them to be stored and reused. Considering these aspects, we introduce two stages within DIDRL: \emph{Intrinsic Pattern Modeling (IPM)} and \emph{Spatiotemporal Dynamic Extraction (SDE)}.

\subsubsection{Stage 1: Intrinsic Pattern Memory (IPM)}  
Wind turbines exhibit intrinsic spatial and temporal characteristics due to factors such as altitude, terrain, and long-term weather patterns. However, explicitly incorporating geographical location data may introduce inaccuracies; for instance, turbines located in close proximity might lie on different sides of a mountain, leading to misleading spatial correlations.

\begin{figure}
    \centering
    \includegraphics[width=1\linewidth]{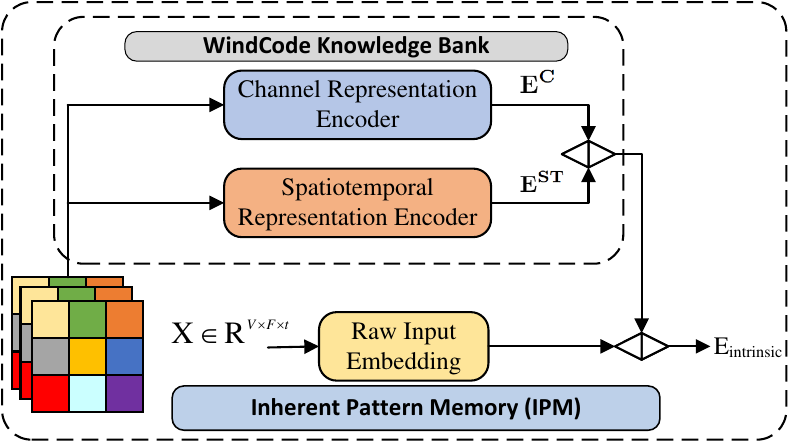}
    \caption{Architecture of IPM and WindCode.}
    \label{fig:IPM}
\end{figure}

To overcome this, we propose the \emph{Intrinsic Pattern Memory (IPM)} module, which learns and stores intrinsic embeddings that capture the long-term, intrinsic features among turbines. The architecture of IPM is shown in Fig.~\ref{fig:IPM}. Formally, let
\begin{equation}
    \mathbf{E}_{\text{intrinsic}} \in \mathbb{R}^{V \times F \times t \times D},
\end{equation}
denote the learned intrinsic embedding matrix, where $D$ is the embedding dimension, $V$ represents the number of instances in the dataset, corresponding to the number of wind turbines in the wind farm. These embeddings are optimized during training and then stored as a \textbf{codebook} (see Section~\ref{sec:codebook}). At inference time, the intrinsic features can be retrieved in $O(1)$ time, significantly reducing computational overhead.

\subsubsection{Stage 2: Spectral Dynamics Extractor (SDE)}  
\begin{figure}
    \centering
    \includegraphics[width=1.0\linewidth]{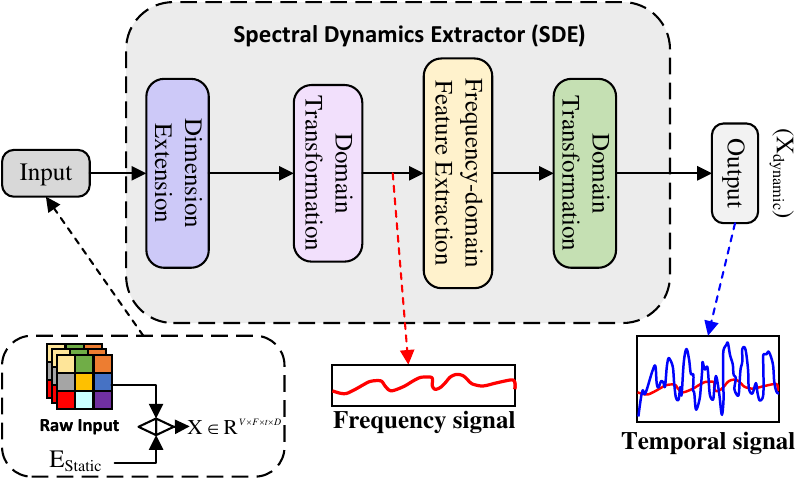}
    \caption{The SDE Module Extracts Frequency-Domain Features Using MLP and Projects Them Back to the Time Domain for Prediction.}
    \label{fig:SDE}
\end{figure}

Through an in-depth analysis of the advantages of frequency-domain features, we demonstrate that such features can effectively capture critical frequency-band components in prediction tasks while providing global window information. These characteristics prove particularly beneficial for wind power forecasting scenarios. Consequently, we have developed an efficient frequency-domain feature extraction framework that incorporates lightweight deployment considerations for turbine edge devices—\emph{Spectral Dynamics Extractor (SDE)} (see Fig.~\ref{fig:SDE}).

\begin{enumerate}
    \item \textbf{Domain Transformation}: We apply the \emph{Fourier Transform} to decompose the time-series signal into its constituent frequencies. This is particularly beneficial for wind farm scenarios, as wind speed and wind direction exhibit strong periodicity. By transforming the data into the frequency domain, the model can more effectively capture these periodic patterns and trends. Specifically, we transform the input $X$, which combines the raw input with the representation $E_{intrinsic}$ learned from the IPM module, into the frequency domain:
    \begin{equation}
        \hat{X}(f) = \sum_{t=0}^{T-1} X(t) e^{-j 2\pi f t / T},
    \end{equation}
    where $f$ is the frequency variable, $t$ is the time variable, and $j$ is the imaginary unit, defined as the square root of -1. After extracting the frequency-domain features, we apply the \emph{Inverse Fourier Transform} to map them back to the time domain:
    \begin{equation}
        X_{dynamic}(t) = \mathcal{F}^{-1}(\hat{X}'(f)) = \frac{1}{T} \sum_{f=0}^{T-1} \hat{X}'(f) e^{j 2\pi f t / T}.
    \end{equation}

    \item \textbf{Frequency-Domain Feature Extraction}: After applying the Fourier Transform, the data is converted into complex-valued representations, expressed as $\hat{X}(f) = X_r + jX_i$, where $X_r$ and $X_i$ denote the real and imaginary components of $\hat{X}(f)$, respectively. To effectively process these frequency-domain representations, we employ a frequency-domain MLP that separately transforms the real and imaginary components. Frequency-domain MLPs provide smoothing and global representation advantages, making them particularly effective in capturing long-term patterns within the data. This is crucial for complex signals such as wind speed and wind direction, as it enables the model to focus on fundamental trend variations. Additionally, the MLP can model specific frequency components, enhancing its ability to learn periodic signals. This improves the model’s capacity to recognize cyclical variations in wind patterns, which is essential for accurate forecasting in wind farms. The frequency-domain MLP is formulated as follows:
    \begin{equation}
        O_r = \text{LeakyReLU}(X_r W_r - X_i W_i + b_r),
    \end{equation}
    \begin{equation}
        O_i = \text{LeakyReLU}(X_i W_i - X_r W_r + b_i),
    \end{equation}
    where $W_r$ and $W_i$ are learnable weight matrices, $b_r$ and $b_i$ are bias terms, and $O_r$ and $O_i$ are the transformed versions of $X_r$ and $X_i$, respectively.
\end{enumerate}

This module effectively captures dynamic variations in wind conditions by focusing on key frequency components, providing a global view of the short-term dynamics.

Overall, in conventional end-to-end models, such as GCN or Transformer, there is no explicit distinction between the long-term intrinsic characteristics of wind turbines (e.g., turbine type, location) and dynamic spatiotemporal features (e.g., wind speed, wind direction). However, in our DIDRL module, we employ a dual-stage learning approach to separately capture intrinsic characteristics and dynamic spatiotemporal features. This ensures the stability of intrinsic features while better capturing the periodicity of spatiotemporal patterns. Furthermore, thanks to the codebook mechanism, our computational cost is significantly lower than that of traditional models, enhancing the model's scalability.

\subsection{WindCode Mechanism}
\label{sec:codebook}
Due to the high heterogeneity and complex spatiotemporal dependencies in wind farm data, traditional feature extraction methods often struggle to effectively model these relationships. To address this challenge, we propose WindCode, an adaptive knowledge bank mechanism designed for wind farm data.

WindCode enables the embedding, storage, and efficient retrieval of key wind farm features, allowing the model to access learned wind patterns at an extremely low computational cost during inference. The key features of WindCode include:

\begin{itemize} \item \textbf{Spatial-aware Storage} automatically learns implicit relationships between turbines without relying on fixed geographical information, making it robust to irregular turbine layouts and complex terrain influences.

\item \textbf{Temporal Pattern Learning} captures both long-term trends and short-term fluctuations in wind speed, wind direction, and meteorological conditions, improving prediction stability.

\item \textbf{Channel-Aware Encoding} encodes different channels (e.g., wind speed, temperature), which are essentially the features, which contribute unequally to the prediction task. WindCode employs a channel attention mechanism to adaptively adjust the importance of each feature.
\end{itemize}

Formally, WindCode is represented as a mapping structure: 
\begin{equation}
    {WindCode}: \{X \xrightarrow{}Z\},
\end{equation}
where $\mathbf{X} \in \mathbb{R}^{N \times F \times t}$ represents the input features from wind turbines (including meteorological and operational variables), and $Z$ denotes the corresponding tensor mapped by WindCode. During the inference phase, the model retrieves relevant information from WindCode by performing a lookup:
\begin{equation}
    \hat{E} = S(WindCode, X),
\end{equation}
where $S$ is responsible for retrieving the spatiotemporal features from WindCode that best match the current input $\mathbf{X}$ and incorporating them into the final prediction.
\begin{figure}
    \centering
    \includegraphics[width=1.0\linewidth]{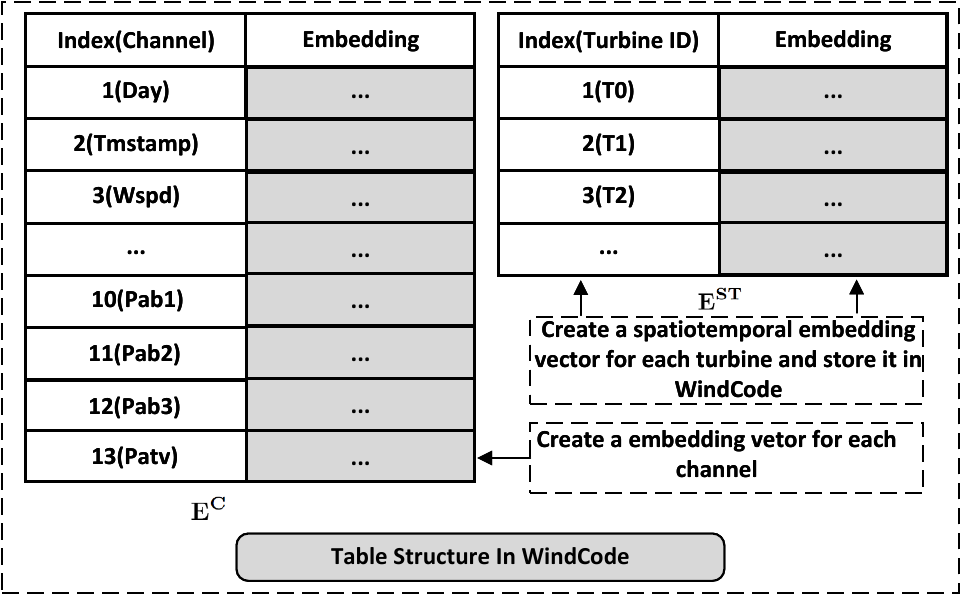}
\caption{Diagram of WindCode Storage Structure for Direct Lookup during Inference.}
    \label{fig:WindCode}
\end{figure}

\textbf{Channel Representation Encoder} $\mathbf{(E^C)}$ is compatible with the self-attention mechanism, allowing it to independently learn the weights of each channel. This enables the model to dynamically adjust the contribution of different features. Furthermore, it integrates efficiently with spatiotemporal features. Spatially, it effectively captures spatial relationships (e.g., relative positions of wind turbines), while temporally, it enhances the model's ability to capture temporal dynamics. The Channel Representation is defined as follows:

\begin{equation}
    \mathbf{E^{C}}=\{Z^C\}^{\times F}, where \ \mathbf{E^C} \in \mathbb{R}^{F \times N \times D_c}. 
 \end{equation}

\textbf{Spatiotemporal Representation Encoder} $\mathbf{(E^{ST})}$ exhibits high spatiotemporal adaptability, enabling it to model various spatial relationships while distinguishing short-term fluctuations from long-term trends in the time domain. Additionally, it enhances the model's adaptability to extreme weather conditions (e.g., heavy rain, cold waves) by leveraging historical data to capture these patterns, thereby improving prediction robustness. The spatiotemporal representation is defined as follows:
\begin{equation}
    \mathbf{E^{ST}}=\{Z^{ST}\}^{\times N}, where \ \mathbf{E^{ST}} \in \mathbb{R}^{F \times N \times t\times D_{st}}.
 \end{equation}

Thanks to the efficient mapping mechanism, the model can directly retrieve the intrinsic features by looking them up from WindCode during the inference phase (see Fig.~\ref{fig:WindCode}), eliminating the need for redundant computations. This significantly reduces computational overhead and enhances inference efficiency.

\section{Experiments}
\label{sec:experience}
\subsection{Dataset}
The dataset used in this study is from a wind farm operated by Longyuan Power Group, a leading wind power producer in China~\citep{zhou2022sdwpf}. It consists of Supervisory Control and Data Acquisition (SCADA) measurements recorded at ten-minute intervals from each of the 134 wind turbines within the wind farm, totaling 4,727,520 entries over a span of 245 days. The high temporal resolution of the dataset requires models capable of effectively capturing short-term temporal dependencies. For privacy and security reasons, the specific geographic location of the wind farm is not publicly disclosed.

The dataset includes a diverse range of features, such as internal turbine parameters—nacelle temperature (feature 7) and pitch angles (features 9, 10, and 11)—as well as external environmental conditions, including wind speed (feature 4), wind direction (feature 5), and ambient temperature (feature 6). These variables are crucial for accurately modeling the operational behavior of the turbines. A detailed summary of the dataset’s attributes is provided in Table~\ref{tab:dataset_spec}. 

For training and evaluation, the data is divided into training, validation, and test sets using a 7:1:2 ratio. In the experiments, we denote the number of historical time steps as $T$, and the number of future time steps to be predicted as $P$.

\begin{table}[htbp]
\centering
\caption{Dataset Details.}
\label{tab:dataset_spec}
\begin{tabular}{lll}
\toprule
\textbf{No} & \textbf{Feature} & \textbf{Specification} \\ \hline
1 & TurbID & Wind turbine ID \\ 
2 & Day & Day of the record \\ 
3 & Tmstamp & Created time of the record \\ 
4 & Wspd (m/s) & The wind speed recorded by the anemometer \\ 
5 & Wdir ($^{\circ}$) & Angle between wind direction and nacelle position \\ 
6 & Etmp ($^{\circ}$C) & Temperature of the surrounding environment \\ 
7 & Itmp ($^{\circ}$C) & Temperature inside the turbine nacelle \\ 
8 & Ndir ($^{\circ}$) & Nacelle direction, i.e.the yaw angle of the nacelle \\ 
9 & Pab1 ($^{\circ}$) & Pitch angle of blade 1 \\ 
10 & Pab2 ($^{\circ}$) & Pitch angle of blade 2 \\ 
11 & Pab3 ($^{\circ}$) & Pitch angle of blade 3 \\ 
12 & Priv (kW) & Reactive power \\ 
13 & Patv (kW) & Active power (Target variable) \\ 
\bottomrule

\end{tabular}
\end{table}

\subsection{Evaluation Metrics}
\subsubsection{Accuracy Metrics} We employed two commonly-used metrics to evaluate the accuracy of the predictions: Mean Absolute Error (MAE) and Root Mean Squared Error (RMSE)~\citep{makridakis2018statistical, wan2013probabilistic, chai2014root}. MAE measures the average absolute difference between the predicted and actual values, providing a robust indication of the magnitude of prediction errors in regression tasks. RMSE, a widely used metric in regression, evaluates the square root of the average squared differences between predicted and actual values. Unlike Mean Squared Error (MSE), RMSE ensures that the units of the error are consistent with those of the predicted and actual values. Lower MAE and RMSE values indicate higher prediction accuracy.

\begin{sidewaystable*}
\centering
\caption{Accuracy Comparison for Predictions at Different Time Points with a 24-Hour Past Time Window.}
\label{tab:wind_forecast}
\begin{tabular}{lcccccccc}
\toprule
Method    & \multicolumn{2}{c}{T:24h p:1h} & \multicolumn{2}{c}{T:24h p:2h} & \multicolumn{2}{c}{T:24h p:4h} & \multicolumn{2}{c}{Average} \\
          & MAE    & RMSE   & MAE     & RMSE    MAE    & RMSE   & MAE     & RMSE    & \\
\midrule
SGUR      & \textbf{58.6954} & \textbf{75.1264} & 68.6212 & 86.7400 & 55.1214 & 70.5893 & 60.8126 & 77.4852 \\
AutoCTS   & 60.8447 & 76.9135 & 82.3135 & 100.3703 & 59.4577 & 77.0625 & 67.5386 & 84.7821 \\
STSSL     & 96.8748 & 113.9080 & 112.8095 & 130.6627 & 88.8311 & 109.0009 & 99.5051 & 117.8572 \\
XTGN      & 58.7126 & 75.1900 & 75.9217 & 94.8745 & 56.6554 & 71.6742 & 63.7632 & 80.5795 \\
\midrule
DSTA-Net & 61.1174 & 76.6659 & \textbf{58.7954} & \textbf{74.9924} & \textbf{52.3634} & \textbf{67.5316} & \textbf{57.4254} & \textbf{73.0633} \\
\bottomrule
\end{tabular}
\end{sidewaystable*}

\subsubsection{Lightness Metrics} In alignment with established practices and to mitigate variations due to different DL frameworks, operating system configurations, and external factors like concurrently running applications, we assess the computational efficiency of forecasting models by measuring the number of floating point operations (FLOPs) and the number of parameters (Params) involved during inference~\citep{han2015deep, molchanov2016pruning}. This methodology follows the conventions of prior research. Additionally, we report the inference latency on devices with limited computational resources~\citep{cheng2017survey, cai2019once, lee2023resource}. While these metrics provide important insights, they may vary depending on hardware specifications, software configurations, implementation details, and other influencing factors.

\subsection{Baselines Models for Comparisons}
To evaluate the performance of our proposed model, we adopt five state-of-the-art (SOTA) models as baselines for comparison, ranging from RNN-based models to more complex frameworks leveraging neural architecture search (NAS) and spatiotemporal convolutions. These models vary in their computational complexity and approach to modeling spatiotemporal dependencies:

\begin{itemize}
    \item \textbf{SGUR}~\citep{zhang2023sgru} : A model that enhances performance by combining structured GRU layers, nonlinear components, and temporal embeddings.
    
    \item \textbf{AGCRN}~\citep{bai2020adaptive}: A comprehensive model with high computational cost that captures dynamic spatial dependencies over multiple temporal scales.
    
    \item \textbf{AutoCTS}~\citep{wu2021autocts}: A framework based on neural architecture search (NAS) that incorporates various spatiotemporal blocks using different spatial and temporal operators, and autonomously discovers their interconnections through a search mechanism.
    
    \item \textbf{STSSL}~\citep{ji2023spatio}: A framework that leverages spatio-temporal convolutional layers and self-supervised training to model spatial and temporal variability.

    \item \textbf{XTGN}~\citep{kalander2022wind}: A novel architecture integrating gated temporal convolutions and spatial graph convolutions to learn temporal and spatial dependencies in time series data.
\end{itemize}

\subsection{Implementation} The proposed model is implemented in PyTorch and trained on an NVIDIA 4090 GPU with 48GB of memory. Our architecture incorporates the WindCode mechanism that stores learned spatiotemporal features during training and retrieves them during inference, reducing computational overhead. The model includes multiple spatiotemporal encoding layers with adaptive embedding and frequency-domain feature extraction to enhance representation learning. Input features are processed through an embedding layer, followed by temporal and spatial transformations that capture dynamic dependencies. Final predictions are made using a multi-layer perceptron (MLP).

For training, we use the Adam optimizer with an initial learning rate of 0.001, running for a total of 100 epochs. A learning rate decay strategy is applied, reducing the learning rate by a factor of 0.0001 every 20 epochs. The loss function used is mean squared error (MSE)~\citep{jadon2024comprehensive}, ensuring accurate power prediction. During inference, the pre-learned WindCode is utilized to retrieve stored spatiotemporal embeddings, minimizing redundant computations and enhancing efficiency.

\subsection{Accuracy Comparison}
In this experiment, we compared the performance of multiple baseline models, including SGUR~\citep{zhang2023sgru}, AutoCTS~\citep{wu2021autocts}, STSSL~\citep{ji2023spatio}, XTGN~\citep{kalander2022wind}, and our proposed DSTA-Net, in the task of wind power forecasting. The models were evaluated based on their Mean Absolute Error (MAE) and Root Mean Square Error (RMSE) at different forecast horizons: 1 hour (p:1h), 2 hours (p:2h), and 4 hours (p:4h), using a 24-hour past time window (T:24h). The results are presented in Table~\ref{tab:wind_forecast}.

\begin{figure}
    \centering
    \includegraphics[width=1.0\linewidth]{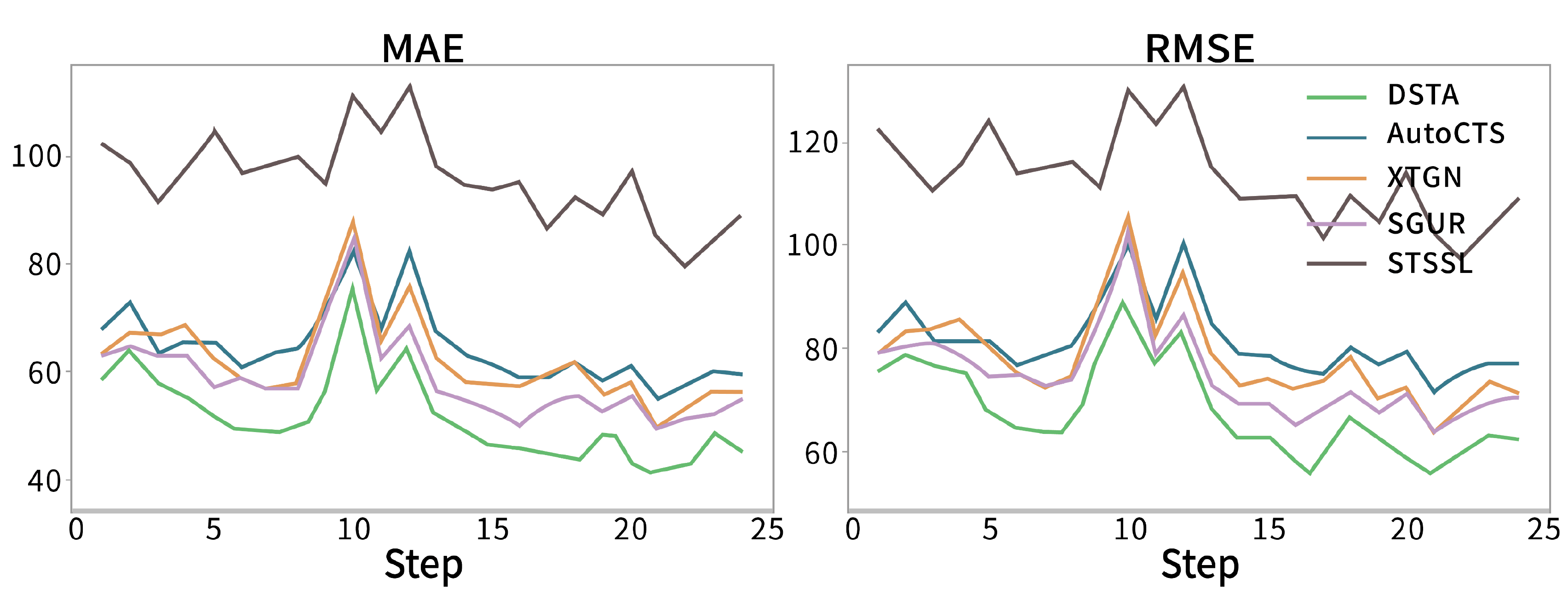}
    \caption{Accuracy Comparison for 4-Hour Predictions with a 24-Hour Time Window (T:24h, p:4h, 1 step = 10 mins).}

    \label{fig:Robustness}
\end{figure}

In addition to the table, Fig.~\ref{fig:Robustness} also shows the trend of the accuracy comparison across 4-hour predictions (T:24h p:4h), reinforcing the performance trends observed in the table.

From the comparison, it is evident that DSTA-Net outperforms all the baseline models in terms of both MAE and RMSE across all time horizons. Specifically, DSTA-Net achieves the lowest MAE and RMSE values at all forecast points, with a significant improvement in longer-term forecasts (T:24h p:4h). For instance, in the 4-hour forecast (T:24h p:4h), DSTA-Net records an MAE of 52.3634 and RMSE of 67.5316, which are substantially lower than those of the best-performing baseline, SGUR, with an MAE of 55.1214 and RMSE of 70.5893.

When comparing the average performance over all time points, DSTA-Net maintains the best performance, with an average MAE of 57.4254 and RMSE of 73.0633, outperforming SGUR, which achieved an average MAE of 60.8126 and RMSE of 77.4852. In contrast, STSSL exhibits significantly higher error values, with an average MAE of 99.5051 and RMSE of 117.8572, indicating its lower effectiveness for this forecasting task.

In summary, DSTA-Net demonstrates superior accuracy in forecasting wind power generation across multiple forecast horizons, making it the most efficient and reliable model for this task, particularly when computational efficiency and accuracy are crucial in real-time applications.

\begin{sidewaystable*}
\centering
\caption{Accuracy Comparison across DSTA-Net's Variants.}
\label{tab:Ablation Study}
\begin{tabular}{lcccccccc}
\toprule
Method    & \multicolumn{2}{c}{T:24h p:1h} & \multicolumn{2}{c}{T:24h p:2h} & \multicolumn{2}{c}{T:24h p:4h} & \multicolumn{2}{c}{Average} \\
          & MAE    & RMSE   & MAE     & RMSE    & MAE    & RMSE   & MAE     & RMSE    \\
\midrule
DSTA-Net/$E^{C}$   &67.5545  & 82.9548 &
  61.4342  &  76.5391    &    56.0280  & 70.9052    &  61.6722  &   76.7997    \\
DSTA-Net/$E^{ST}$      & 68.7379 & 83.4835 &   61.5224 & 77.5191 & 55.1214 & 56.0280 & 61.7939 & 72.3435 \\
DSTA-Net/IPM   & 66.1166 & 81.6654  &   62.4654    &   77.6598    &   58.1510    &    73.1615    &   62.2443    &  77.4955    \\
DSTA-Net/SDE   & 66.4073 & 80.9175 & 61.6648 & 77.7471 & 53.2410 & 69.1628 & 60.4377 & 75.9425 \\

\midrule
DSTA-Net & \textbf{61.1174} & \textbf{76.6659} & \textbf{58.7954} & \textbf{74.9924} & \textbf{52.3634} & \textbf{67.5316} & \textbf{57.4254} & \textbf{73.0633} \\
\bottomrule
\end{tabular}
\end{sidewaystable*}

\begin{table}[ht]
  \centering
  \caption{Efficiency Comparison across Baselines.}
  \label{tab:lightness}
  \begin{tabular}{l
    S[table-format=3.2]
    S[table-format=3.2]
    S[table-format=3.2]
  }
    \toprule
    Method    & {Params (K)} & {FLOPs (M)} & {Latency (ms)} \\
    \midrule
    SGUR      & \textbf{198.61}    & 336.76   & 271.00        \\
    AGCRN     & 781.51     & 75.64    & 257.32        \\
    AutoCTS   & 272.42    & 456.45    & 420.01       \\
    STSSL     & 209.57    & 112.52 & 445.04    \\
    XTGN      & 507.16    & 277.07 & 268.45        \\
    \midrule
    DSTA-Net & 303.37 & \textbf{14.70} & \textbf{94.98}    \\
    \bottomrule
  \end{tabular}
\end{table}

\subsection{Efficiency Comparison}
This study systematically analyzes the efficiency of each model, with each model using a time step of 20 to predict the following 10 time steps. All models are compared under the same optimized parameters to avoid experimental biases caused by differences in parameter configurations, ensuring the fairness and reliability of the experiments.

In wind power forecasting tasks, real-time performance is a critical metric, highlighting the importance of FLOPs and latency. Given the dynamic nature of wind resources, wind speed and direction can fluctuate significantly within short periods, necessitating low-latency predictions to rapidly adjust power generation strategies. Otherwise, delayed forecasts may lead to scheduling errors in the power grid. This underscores the need for minimal latency. Moreover, considering the constraints of embedded and edge deployments, many wind farms have limited computational resources and cannot afford the high computational overhead of models with large FLOPs.

As shown in Table~\ref{tab:lightness}, DSTA-Net outperforms the baseline models in terms of both FLOPs (14.70M) and latency (94.98ms). While RNN-based models, such as SGUR, are computationally expensive due to their sequential nature and dependence on long-range temporal dependencies, DSTA-Net avoids such slow processing, achieving significant efficiency improvements. For example, SGUR has a high FLOP count of 336.76M and latency of 271.00ms, reflecting the burden of sequential processing.

AutoCTS, which is discovered through Neural Architecture Search (NAS), also presents high computational overhead. The model’s flexible architecture, which incorporates multiple spatial-temporal blocks, requires extensive computations, leading to 456.45M FLOPs and 420.01ms latency. While NAS allows AutoCTS to adaptively discover effective architectures, it comes at a cost of increased computational demands.

XTGN, which integrates gated temporal convolutions and spatial graph convolutions, faces similar inefficiencies. The combined use of convolutions over both temporal and spatial domains results in large parameter counts and high computational costs, with FLOPs of 277.07M and latency of 268.45ms. These additional convolutions, while enhancing performance, significantly increase the computational load.

AGCRN, another baseline model, computes dynamic spatial dependencies over multiple temporal scales. This multiscale approach, while effective in modeling complex relationships, comes with a substantial computational cost. AGCRN’s extensive parameterization and cross-scale dependency modeling contribute to its high parameter count of 781.51K, with a FLOP count of 75.64M and a latency of 257.32ms. The complexity of modeling over multiple temporal scales makes AGCRN slower compared to DSTA-Net, especially when large-scale dependencies are involved.

In contrast, DSTA-Net uses the WindCode Mechanism, which improves efficiency by storing learned spatiotemporal features and retrieving them during inference. This design significantly reduces computational overhead, making DSTA-Net highly efficient in terms of both FLOPs and latency. Although DSTA-Net has a relatively higher parameter count (303.37K), its optimized architecture allows for minimal computational resource usage, making it ideal for edge deployments in wind farms.

These findings demonstrate that DSTA-Net not only achieves superior accuracy but also excels in computational efficiency, making it the most suitable model for real-time forecasting in resource-constrained wind farm environments.

\subsection{Ablation Studies}

\begin{table}[ht]
  \centering
  \caption{Efficiency comparison w/wo WindCode}
  \label{tab:WindCode lightness}
  \begin{tabular}{l
    S[table-format=3.2]
    S[table-format=3.2]
    S[table-format=3.2]
  }
    \toprule
    Method    & {Params (K)} & {FLOPs (M)} & {Latency (ms)} \\
    \midrule
    DSTA-Net/WindCode & \textbf{56.84} & 14.70 & 170.36 \\
    DSTA-Net & 303.37 & 14.70 & \textbf{94.98}    \\
    \bottomrule
  \end{tabular}
\end{table}
All parameters in the ablation studies remain identical to those in the original experiment. The ablated modules are presented as follows:

\begin{itemize}
    \item \textbf{DSTA-Net}/$\mathbf{E^C}$: The Channel Representation Encoder ($E^C$) was removed from the IPM module, with the embedding dimension unchanged.
    
    \item \textbf{DSTA-Net}/$\mathbf{E^{ST}}$: The Spatiotemporal Representation Encoder ($E^{ST}$) was removed, while maintaining the same embedding dimension.

    \item \textbf{DSTA-Net}/\textbf{IPM}: The entire IPM module was removed, leaving only the Raw Input Embedding layer.

    \item \textbf{DSTA-Net}/\textbf{SDE}: The SDE module, responsible for extracting dynamic features in frequency domain, was replaced with a standard MLP operating in time domain.

    \item \textbf{DSTA-Net}/\textbf{WindCode}: The WindCode mechanism was ablated, keeping the original embedding dimension without the retrieval-based structure.
\end{itemize}
The accuracy ablation studies results in Table~\ref{tab:Ablation Study} highlight the contribution of each DSTA-Net module. Variants without the IPM module (DSTA-Net/$E^C$, DSTA-Net/$E^{ST}$) show higher prediction errors, indicating the importance of the $E^C$ and $E^{ST}$ components of the IPM-WindCode module for capturing spatiotemporal patterns in wind farm data. Removing the entire IPM module leads to a significant increase in prediction error, especially for long-horizon forecasts, emphasizing its role in modeling long-term dependencies.

In the DSTA-Net/SDE variant, removing the SDE module significantly reduces prediction accuracy, highlighting the importance of frequency-domain feature extraction in the SDE module. These results confirm the SDE module's effectiveness in capturing dynamic spatiotemporal features.

After ablating the WindCode mechanism (see TABLE~\ref{tab:WindCode lightness}), we observed that while FLOPs remained unchanged, the number of parameters decreased and latency nearly doubled. Removing the embedding layer for storing intrinsic patterns reduced the number of parameters but increased inference latency. This shows that the WindCode mechanism reduces computational overhead and enhances real-time efficiency. Even without WindCode, DSTA-Net outperforms baseline models in terms of latency, underscoring the lightweight design of our architecture.

\section{Conclusions and Future Work}
\label{sec:conclusions}
We proposed a novel Decoupled Spatio-Temporal Adaptive Network, DSTA-Net, designed for both accurate and efficient wind power forecasting. By introducing a dual-stage feature decoupling module—Decoupled Intrinsic-Dynamic Representation Learning (DIDRL)—our model captures both intrinsic and dynamic patterns, achieving high forecasting accuracy. The integration of the WindCode mechanism further reduces FLOPs and latency, optimizing computational efficiency for resource-constrained edge environments. Experimental results demonstrate the superiority of our approach in forecasting accuracy and robustness compared to existing baselines.

Future work will focus on incorporating physical constraints and meteorological simulation data into the model, aiming to enhance its ability to handle real-world environmental variations. Additionally, we will explore scalable deployment strategies for large-scale wind farm networks in real-time applications, ensuring that the model can efficiently operate across extensive systems. Moreover, multi-objective Neural Architecture Search (NAS) will be utilized to identify models with both high accuracy and lightweight hyperparameters, optimizing performance while maintaining computational efficiency.

\bibliographystyle{elsarticle-harv} 
\bibliography{reference}

\end{document}